\pdfoutput=1
\documentclass{article}

\usepackage{microtype}
\usepackage{graphicx}
\usepackage{epstopdf-base}
\usepackage{booktabs}
\usepackage{xcolor}
\usepackage{hyperref}

\usepackage[preprint]{icml2027}

\usepackage{amsmath}
\usepackage{amssymb}
\usepackage[capitalize,noabbrev]{cleveref}

\newcommand{\AstraOverall}{98.58}
\newcommand{\NeonOverall}{92.36}
\newcommand{\PairedGap}{6.22}
\newcommand{\PairedLayouts}{5}
\newcommand{\PairedLayoutsWord}{five}
\newcommand{\PairedEpisodes}{230}
\newcommand{\SharedEpisodes}{229}
\newcommand{\PairedTasks}{46}
\newcommand{\PairedWins}{30}
\newcommand{\PairedTies}{197}
\newcommand{\PairedLosses}{2}
\newcommand{\TaskWins}{14}
\newcommand{\TaskTies}{31}
\newcommand{\TaskLosses}{1}
\newcommand{\AstraFullTasks}{44}
\newcommand{\NeonFullTasks}{31}
\newcommand{\AstraFailCount}{3}

\newcommand{\AstraFailTasks}{2}

\newcommand{\AstraRerunCount}{4}
\newcommand{\AstraGenS}{100.00}
\newcommand{\AstraGenR}{98.67}
\newcommand{\AstraGen}{99.33}
\newcommand{\AstraPrec}{95.00}
\newcommand{\AstraLong}{100.00}
\newcommand{\AstraMem}{100.00}

\newcommand{\AstraSuccessCount}{227}
\newcommand{\AstraSuccessRate}{98.7}
\newcommand{\NeonGenS}{84.33}
\newcommand{\NeonGenR}{82.83}

\newcommand{\NeonPrec}{97.50}

\newcommand{\NeonSuccessRate}{86.1}
\newcommand{\AstraGenDrop}{1.33}
\newcommand{\NeonGenDrop}{1.50}

\newcommand{\AstraPrecSuccessRate}{95.0}

\newcommand{\NeonPrecSuccessRate}{97.5}
\newcommand{\MeanEpisodeDiff}{9.50}
\newcommand{\RoundAstraMin}{96.88}
\newcommand{\RoundAstraMax}{100.00}
\newcommand{\RoundNeonMin}{89.79}
\newcommand{\RoundNeonMax}{94.90}
\newcommand{\RoundPrecAstraMin}{87.50}
\newcommand{\RoundPrecAstraMax}{100.00}

\newcommand{\AstraExcludedLayouts}{4}
\newcommand{\AstraAdvancedTasks}{3}
\newcommand{\AstraAdvancedTaskList}{\texttt{fill\_\allowbreak egg\_\allowbreak holder}, \texttt{imitate\_\allowbreak sorting\_\allowbreak sequence} and \texttt{make\_\allowbreak kong}}

\newcommand{\NeonExcludedLayouts}{5}
\newcommand{\NeonAdvancedTasks}{4}
\newcommand{\TasksStd}{22}
\newcommand{\TasksGen}{24}
\newcommand{\RefCacheDate}{2026-12-17}
\newcommand{\RefSiteStamp}{2026-12-16}
\newcommand{\RefRows}{24}
\newcommand{\RefStarred}{18}

\newcommand{\RefDefaultAgentRows}{12}
\newcommand{\RefDefaultAgent}{GPT-6 Astra}
\newcommand{\RefIncludesOpen}{13}
\newcommand{\RefTopName}{HexaShell}

\newcommand{\RefTopScore}{89.80}

\newcommand{\RefUnstarredTopName}{HERON-WorldRUA}
\newcommand{\RefUnstarredTopScore}{85.87}
\newcommand{\AstraMinusRefTop}{8.78}
\newcommand{\NeonMinusRefTop}{2.56}
\newcommand{\AstraMinusRefUnstarred}{12.71}

\newcommand{\RefMaxPrecName}{PyRUA-REAL}
\newcommand{\RefMaxPrec}{93.04}
\newcommand{\AstraPrecMinusRefMaxPrec}{1.96}
\newcommand{\NeonPrecMinusRefMaxPrec}{4.46}

\newcommand{\RefMainRows}{8}
\newcommand{\AstraNotFullTasks}{\texttt{play\_\allowbreak Xylophone} (0, 100, 100, 0, 100) and \texttt{store\_\allowbreak laptop\_\allowbreak and\_\allowbreak headphones\_\allowbreak random} (100, 100, 20, 100, 100)}

\newcommand{\AstraPrecNotFullScores}{0, 100, 100, 0, 100}
\newcommand{\NeonPrecNotFullScores}{100, 100, 100, 100, 0}
\newcommand{\NeonLowTaskCount}{4}
\newcommand{\NeonLowTasks}{\texttt{store\_\allowbreak laptop\_\allowbreak and\_\allowbreak headphones} (12.0), \texttt{store\_\allowbreak laptop\_\allowbreak and\_\allowbreak headphones\_\allowbreak random} (20.0), \texttt{fill\_\allowbreak egg\_\allowbreak holder} (40.0) and \texttt{sweep\_\allowbreak blocks} (40.0)}

\newcommand{\EpisodeLossList}{\texttt{play\_\allowbreak Xylophone} (layout 0: 0 vs.\ 100; layout 3: 0 vs.\ 100)}
\newcommand{\EpisodeWinTasks}{15}
\newcommand{\EpisodeWinOftenCount}{5}
\newcommand{\EpisodeWinOftenMin}{3}
\newcommand{\EpisodeWinOftenList}{\texttt{fill\_\allowbreak egg\_\allowbreak holder}, \texttt{store\_\allowbreak laptop\_\allowbreak and\_\allowbreak headphones}, \texttt{pack\_\allowbreak objects\_\allowbreak into\_\allowbreak box\_\allowbreak random}, \texttt{store\_\allowbreak laptop\_\allowbreak and\_\allowbreak headphones\_\allowbreak random} and \texttt{sweep\_\allowbreak blocks}}

\newcommand{\task}[1]{\texttt{#1}}
\newcommand{\us}{\_\allowbreak}
\newcommand{\astra}{Astra}
\newcommand{\neon}{Neon}

\icmltitlerunning{Uni-MapX: Metric Point Clouds as Shared State for Robot-Use Agents}

\makeatletter
\gdef\icmlcorrespondingauthor@text{Hanbin Zhao}
\renewcommand{\printAffiliationsAndNotice}[1]{\global\icml@noticeprintedtrue%
  \stepcounter{@affiliationcounter}%
  {\let\thefootnote\relax\long\def\@makefntext##1{\noindent##1}%
    \footnotetext{%
      \forloop{@affilnum}{1}{\value{@affilnum} < \value{@affiliationcounter}}{%
        \ifnum\value{@affilnum}>1\relax\quad\fi
        \textsuperscript{\arabic{@affilnum}}\ifcsname @affilname\the@affilnum\endcsname%
          \csname @affilname\the@affilnum\endcsname%
        \else
          {\bf AUTHORERR: Missing \textbackslash{}icmlaffiliation.}
        \fi
      }%
      \ifdefined\icmlcorrespondingauthor@text
        \\\textsuperscript{\dag}Equal contribution.\quad\textsuperscript{*}Corresponding author: \icmlcorrespondingauthor@text.
      \else
        {\bf AUTHORERR: Missing \textbackslash{}icmlcorrespondingauthor.}
      \fi
      \ificmlshowauthors\if\relax\detokenize{#1}\relax\else\\#1\fi\fi%

      \ \\
      \Notice@String
    }
  }
}
\makeatother

\begin{document}

\twocolumn[
  \icmltitle{Uni-MapX: Metric Point Clouds as Shared State for Robot-Use Agents}

  \icmlsetsymbol{equal}{\dag}
  \icmlsetsymbol{intern}{\ddag}
  \icmlsetsymbol{corr}{*}

  \vskip -0.10in
  \begin{icmlauthorlist}
    \icmlauthor{Zhaolin Sun}{zju,equal,intern}
    \icmlauthor{Fengyu Yang}{unix,yale,equal}
    \icmlauthor{Sifan Zhou}{unix}
    \icmlauthor{Ziyao Zeng}{yale}
    \icmlauthor{Zhi Tao}{unix}\\
    \icmlauthor{Zequn Qin}{zju}
    \icmlauthor{Hanbin Zhao}{zju,corr}
    \icmlauthor{Hui Qian}{zju}
    \icmlauthor{Alex Wong}{yale}
  \end{icmlauthorlist}

  \icmlaffiliation{zju}{Zhejiang University}
  \icmlaffiliation{unix}{UniX AI}
  \icmlaffiliation{yale}{Yale University}

  \icmlkeywords{robot-use agents, robot manipulation, 3D point clouds, language-model agents}

  \vskip 0.01in
  \centerline{\raisebox{-0.5\height}{{\includegraphics[height=0.40in]{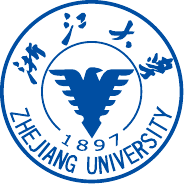}}}\hspace{0.34in}%
              \raisebox{-0.5\height}{{\includegraphics[height=0.25in]{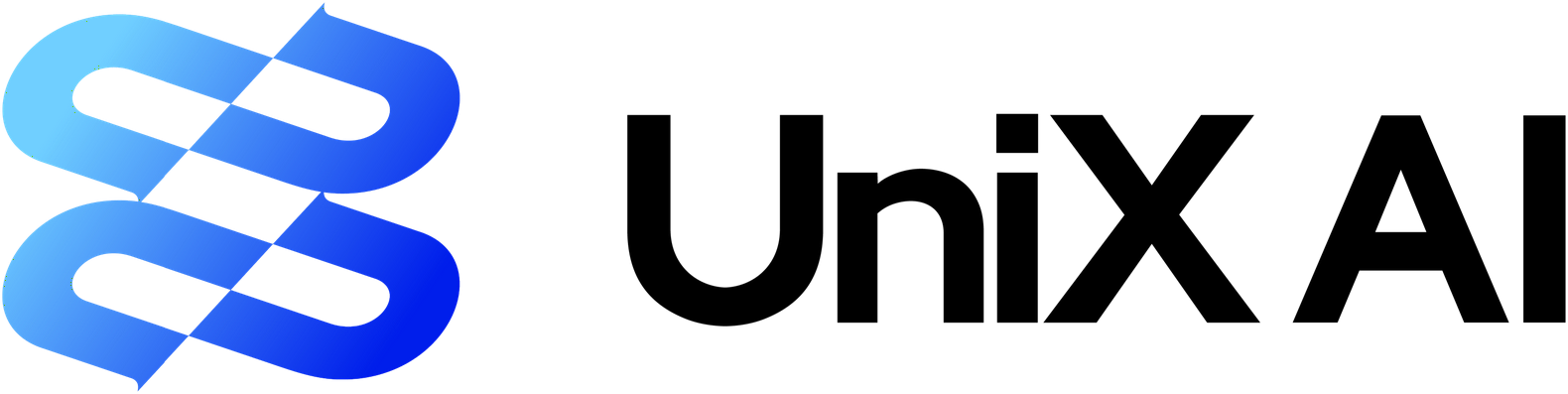}}}\hspace{0.34in}%
              \raisebox{-0.5\height}{{\includegraphics[height=0.25in]{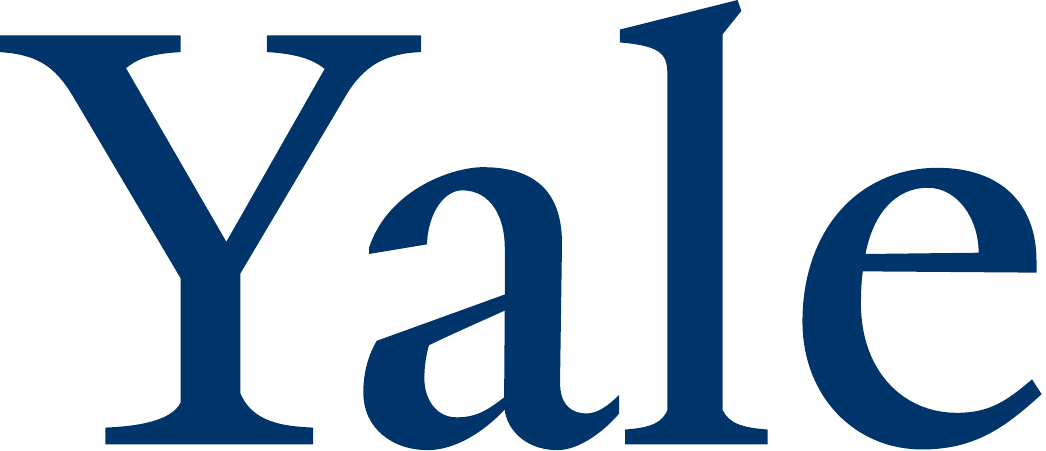}}}}
  \vskip 0.08in

  \centerline{\large\bf Abstract}
  \vskip 0.05in
  \centerline{\begin{minipage}{0.95\textwidth}
  Language models can now operate robots: they look through the robot's cameras, write control code, and read back what happened.
  Yet manipulation is metric. A plug meets its socket within millimetres, and images do not say where things are.
  We present Uni-MapX, a robot-use agent whose perception, planning and manipulation share one state: a metric 3D point cloud built online from RGB wrist-camera motion, without a depth sensor.
  Each point records its precision and recency; contradicted points are removed, and unseen space stays empty.
  The controller acts and previews against this cloud, while the planner queries it as measurements and metric views before committing to motion.
  On the RoboDojo Agent tasks without task-specific training, Uni-MapX scores \AstraOverall{}/100 with GPT-6.3 Astra (\AstraSuccessRate{}\% success) and \NeonOverall{} with Gemini 4 Neon, both above all entries on the public Agent board.
  Complete code and raw evaluation data are available at \url{https://github.com/zhaolin-Sun-AI/Uni-MapX}.
  \end{minipage}}
  \vskip 0.08in

  \begin{minipage}{\textwidth}
  \centering
  {\includegraphics[scale=1]{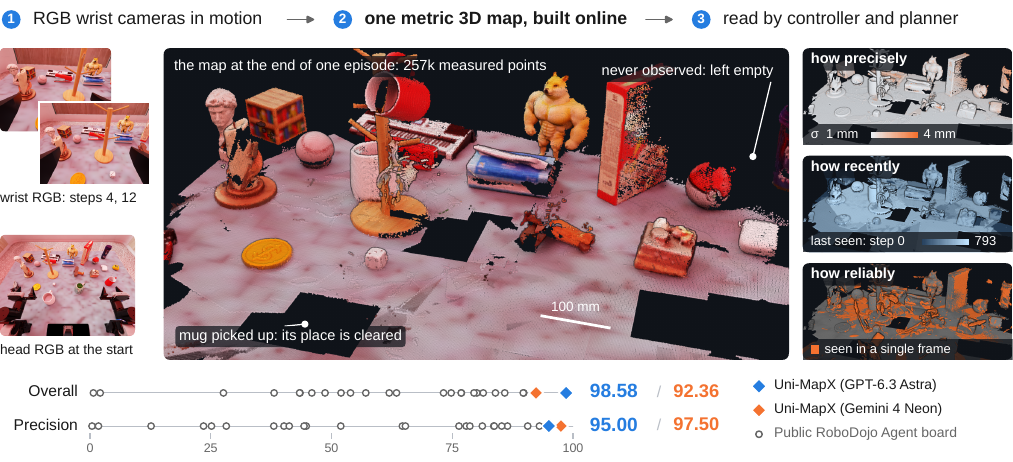}}
  \vskip 0.04in
  \captionof{figure}{\textbf{One metric map, built from RGB wrist motion and shared by the whole agent.}
  \emph{Left:} RGB frames of one recorded episode. \emph{Centre:} the map at the end of that episode, drawn from its stored points and colours; the gap in front is where a mug stood before it was hung on the rack. \emph{Right:} what each point stores besides position and colour. \emph{Bottom:} Uni-MapX's graded scores with both planners beside the public RoboDojo Agent board (\cref{sec:context}).}
  \label{fig:teaser}
  \end{minipage}
  \vskip 0.01in
]

\printAffiliationsAndNotice{\textsuperscript{\ddag}Work done during an internship at UniX AI.}
\hypersetup{pdfsubject={Preprint}}

\section{Introduction}
\label{sec:intro}

A robot that a general-purpose language model can operate does not have to be taught each task.
This is the promise of the \emph{robot-use agent} (RUA): a language model that uses a robot the way it uses a computer, by observing through the robot's cameras, writing and running control code, and reading the result before deciding what to do next \citep{isola2026rua}.
Nothing in the model is trained for the robot or the task. Its competence comes from what it already knows about the world, and from the software that stands between it and the motors.

Manipulation, however, is a metric problem, and images are not metric.
To grasp a handle, clear a rim or seat a plug, the agent must commit to positions, extents and clearances in the robot's frame, and it must know which of them it has actually measured.
The demand is sharpest where parts touch: a key enters its lock, and a tube its rack, only if the last centimetre of motion is right.
A model that reads pictures has to guess depth, and its guesses about hidden or since-changed parts of the scene are silent: nothing in a picture says that the far side of a cup was never observed, or that a box was moved after the picture was taken.
The agent is asked for millimetres and handed pixels.

The missing quantity is already within the robot's reach.
A camera on the wrist moves whenever the arm moves, and two views separated by a known motion determine depth.
A robot with nothing but RGB cameras therefore collects, as a by-product of doing its work, the measurements needed for a metric 3D map of its workspace.
Measuring the scene once, however, is not enough: a single pass still leaves occluded surfaces unseen, and every grasp or placement invalidates part of what was mapped before.
The map must therefore stay valid as the robot changes the scene, and both planning and control must work against it.

We present Uni-MapX, a robot-use agent organised around one principle: perception, planning and manipulation should share a single metric state, and that state should know what it knows (\cref{fig:teaser}).
The state is a point cloud in the robot's frame, built online from wrist-camera motion.
Each point records how precisely and how recently it was measured. Points that newer evidence contradicts are removed, and regions that no camera has seen remain unknown and are never filled in.
The two parts of the agent read this state differently.
The controller \emph{computes} with it: it routes the arms over mapped geometry, extracts the points of an object and their shape, carries the shape of a held object in the gripper frame, and previews action sequences before execution.
The planner \emph{sees} it: when the language model asks, it receives measurements with their uncertainty and coverage, or top, front and side views drawn in metric coordinates, with unobserved space left dark.

This division places the bookkeeping of uncertainty, staleness and occlusion in deterministic code and leaves judgement to the language model.
The planner is not asked to remember which observation is out of date, and it is not shown geometry that was not measured. It is told what is known, how well, and since when, and it decides what to do about the rest, including to look again.

The design asks little of the robot: no depth camera, no training, and no change to the agent between tasks.
On the RoboDojo Agent tasks \citep{chen2026robodojo}, using RGB images and joint angles alone, Uni-MapX scores \AstraOverall{}/100 with GPT-6.3 Astra (\AstraSuccessRate{}\% success; \AstraFullTasks{}/\PairedTasks{} tasks at 100), including \AstraLong{} on long-horizon, \AstraMem{} on memory, \AstraGen{} on generalization (\AstraGenS{} standard, \AstraGenR{} randomised) and \AstraPrec{} on precision.
With Gemini 4 Neon and everything else unchanged, it scores \NeonOverall{} overall and \NeonPrec{} on precision.
Both planners exceed every entry on the public Agent board, where the highest overall score is \RefTopScore{} (\RefTopName{}$^{*}$) and the highest precision is \RefMaxPrec{} (\RefMaxPrecName{}$^{*}$; \cref{sec:experiments}).
Our contributions are as follows.
\begin{itemize}
\setlength{\itemsep}{2.5pt}\setlength{\parskip}{0pt}
\item A robot-use agent in which one online metric point cloud is the shared state of perception, planning and manipulation (\cref{sec:method}).
\item A way to build and maintain that state from RGB wrist motion that represents uncertainty, discards stale geometry and preserves the unknown (\cref{sec:depth,sec:map}).
\item A two-sided interface separating what the controller computes and previews from what the planner sees and queries (\cref{sec:controller,sec:planner}).
\item An evaluation across two planners on RoboDojo, with recorded maps showing how shared metric geometry supports generalization, long-horizon and contact-rich tasks (\cref{sec:experiments}).
\end{itemize}

\section{Related Work}
\label{sec:related}

\textbf{Robot-use agents.}
Language models were first connected to robots as planners over fixed skills \citep{ahn2022saycan,singh2023progprompt} and as writers of policy code \citep{liang2023cap}.
Recent multimodal models are capable enough to close the loop themselves, in the manner of computer-use agents \citep{xie2024osworld}, and a line of work now studies the \emph{harness} that turns a model's decisions into motion: thin and universal harnesses \citep{qu2026roboharness,gao2026hexashell,wang2026auriga}, the robot's native software stack \citep{chu2026openrua}, coding agents as policies \citep{jia2026agp,fu2026capx}, open models \citep{yuan2026democratizing}, and controlled studies of harness design \citep{wang2026justrua,lai2026harness}.
Several of these supply 3D information. K1 offers depth and geometry as perception tools on sensor or simulator depth \citep{li2026k1}; HexaShell intersects object silhouettes across cameras when no depth is rendered \citep{gao2026hexashell}; SOLVE answers sparse depth queries from triangulation, stereo or monocular depth \citep{li2026solve}; and JustRUA finds scene geometry the most helpful addition among those it tests, even as depth predicted from single images \citep{wang2026justrua,bochkovskii2025depthpro}.
These systems obtain geometry per query or per frame. Uni-MapX instead maintains one persistent map with explicit uncertainty and validity, and gives it two readers: the controller, which acts on it, and the planner, which queries it.

\textbf{3D representations for manipulation.}
Language-model programs have composed 3D value maps \citep{huang2023voxposer} and keypoint or part constraints \citep{huang2024rekep,huang2024copa,liu2024moka} from RGB-D observations, and open-vocabulary scene graphs organise fused RGB-D maps for planning \citep{gu2024conceptgraphs}.
Learned policies likewise benefit from voxels, feature fields, multi-view renderings and point clouds \citep{shridhar2022peract,gervet2023act3d,goyal2023rvt,ze2024dp3}, while vision-language-action models map images to actions end to end \citep{brohan2023rt2,kim2024openvla,black2024pi0}.
All of the 3D approaches take depth as given. Uni-MapX assumes RGB only and treats the acquisition of geometry, and the limits of that acquisition, as part of the agent.

\textbf{Online reconstruction.}
Our map builds on classical dense reconstruction: weighted fusion of range measurements \citep{curless1996volumetric,newcombe2011kinectfusion}, hashed voxels \citep{niessner2013voxelhashing}, point-based fusion of surface elements in dynamic scenes \citep{pfister2000surfels,keller2013pointfusion}, removal of geometry along rays that see through it \citep{oleynikova2017voxblox}, and silhouette hulls \citep{laurentini1994visualhull}.
Depth comes from a learned stereo matcher \citep{wen2025foundationstereo} applied to pairs of wrist views; feed-forward multi-view models are an alternative source \citep{wang2024dust3r}.
Moving a sensor to see better draws on active perception \citep{bajcsy1988active}.
Our focus is what an online map must record---uncertainty, staleness and the boundary of what has been seen---so that both a language model and a controller can rely on it while the robot changes the scene.

\textbf{Spatial interfaces for language models.}
Vision-language models reason poorly about metric space from single images, which has motivated training on spatial data \citep{chen2024spatialvlm} and intermediate orthographic views \citep{zhan2026threeviewsense}.
Uni-MapX's planner views are also orthographic, but they are projections of measured points in robot coordinates, produced on request, and they leave unmeasured space visibly empty.

\section{Uni-MapX}
\label{sec:method}

\begin{figure*}[t]
\centering
\includegraphics[scale=1]{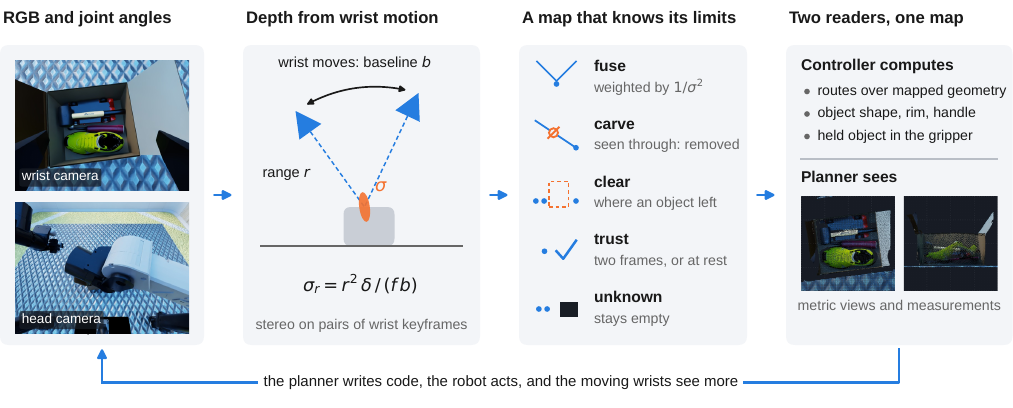}
\vskip -0.05in
\caption{\textbf{Uni-MapX.} The robot has RGB cameras only. As the arms move, pairs of wrist views give depth with an uncertainty $\sigma$ (\cref{sec:depth}), which is fused into a persistent map that removes what has become stale and never fills in what was not seen (\cref{sec:map}). The controller computes with the map (\cref{sec:controller}); the planner sees it as measurements and metric views and acts by writing code (\cref{sec:planner}). Photographs and metric views are recorded from a single planning turn.}
\label{fig:method}
\vskip -0.1in
\end{figure*}

\textbf{Setting.}
A robot-use agent consists of a \emph{planner}, a multimodal language model that is not trained for the robot, and a \emph{controller}, the software through which it perceives and acts.
The robot is a bimanual manipulator with parallel-jaw grippers and three RGB cameras: a fixed head camera and one camera on each wrist.
Each control step delivers three images, joint angles and gripper openings. There is no depth sensor, and Uni-MapX reads no depth from the simulator.
Camera intrinsics follow from the published camera specification, and the pose $T_t$ of a wrist camera at step $t$ follows from forward kinematics of the public robot description, with the arm bases registered once from the first observation.

\textbf{Overview.}
Uni-MapX maintains a map $\mathcal{M}$ of the workspace as surface elements, or \emph{surfels} (\cref{fig:method}), between two readers: a controller that builds and computes on $\mathcal{M}$, and a planner that works in turns---reading the current head image, a text record of the episode and any requested images, issuing read-only queries and previews on $\mathcal{M}$ before replying with a final block of Python that calls the controller to act.
To see how the components work together, consider seating a plug into a socket strip (as in \cref{fig:charger}).
As the arms move, wrist keyframes build metric surfels of the strip and the plug (\cref{sec:depth}), each carrying its precision, recency and coverage (\cref{sec:map}).
The planner queries those measurements and metric views, requests a close wrist scan if the reported uncertainty is too coarse, and plans the grasp and alignment in robot coordinates (\cref{sec:planner}).
Once the jaws close, the controller freezes the plug's points in the gripper frame to track its tip, routes the approach over mapped obstacles (\cref{sec:controller}), and clears the vacated region so subsequent views reflect the updated scene (\cref{sec:map}).

\subsection{Depth from Wrist Motion}
\label{sec:depth}

\textbf{Keyframes and epochs.}
Whenever a wrist camera has translated by more than $4$\,mm or rotated by more than $1.5^\circ$, its image and pose are stored as a keyframe.
A gripper that closes on or releases an object changes the scene, so these events divide the episode into \emph{scene epochs}. Two keyframes are paired for stereo only if they come from the same camera and the same epoch, which keeps most scene changes out of any pair.

\textbf{Pair selection.}
For a reference keyframe the controller selects up to three partners whose optical axes lie within $25^\circ$ of the reference and whose baseline $b$ is mostly lateral and between roughly a tenth and one times the viewing distance.
Ordinary reaching and carrying motions supply such pairs without any dedicated action. When the planner wants a specific region measured, it can also request a scan, a $6$\,cm sideways translation of the wrist aimed at a point.
Frames are fused in order of novelty: a frame is worth a stereo inference only if its pose differs from every view already fused in its epoch. Two frames are fused after each block of motion, and more while the planner is thinking, when the controller is otherwise idle.

\textbf{Depth and its uncertainty.}
Each pair is rectified and passed to a stereo matcher \citep{wen2025foundationstereo}.
A pixel whose match falls outside the partner image is discarded.
For a range $r$ measured with baseline $b$ and focal length $f$ (in pixels), the controller assigns the standard deviation
\begin{equation}
\sigma_r \;=\; \frac{r^2}{f\,b}\,\delta , \qquad \delta = 0.25\ \text{px},
\label{eq:sigma}
\end{equation}
so that distant points and short baselines are trusted less.
Ranges from several partners are combined by inverse-variance weighting after a weighted-median test rejects disagreeing pairs.

\textbf{What is never fused.}
Before a depth image enters the map, the controller removes what it can identify as wrong: pixels on the robot itself, found by projecting the arm geometry into the view; pixels that jump in depth relative to their neighbours; and pixels whose depth falls below the known table plane, which mark a failed match (if they exceed a tenth of the image, the whole depth image is rejected).
A wrist camera whose own gripper carries an object contributes no frames, because the object moves with the camera and shows no parallax.

\subsection{A Map That Knows What It Knows}
\label{sec:map}

\textbf{Surfels.}
The map is a hash of $2$\,mm cells. A surfel $s_i$ in a cell stores a position $p_i$ and colour, both weighted means over its observations $k$ with weights $w_k = \sigma_k^{-2}$, the weight sum $W_i$, the number $n_i$ of distinct frames that observed it, the set of viewing directions among eight azimuth sectors, the last step $t_i$ at which it was seen, and a flag $a_i$ described below.

\textbf{Uncertainty.}
Averaging reduces only the random part of the error. The reported uncertainty of a surfel is
\begin{equation}
\sigma_i \;=\; \sqrt{\,W_i^{-1} + \sigma_0^{2}\,}, \qquad \sigma_0 = \max(1\ \text{mm},\ \rho),
\label{eq:floor}
\end{equation}
where $\rho$ is the root-mean-square distance of the table-level surfels from the table plane, whose height is known. The map thus measures its own systematic error from the one surface whose true position it has, and never reports a precision finer than that.

\textbf{Stale observations.}
The robot changes the scene it is mapping, and frames are often fused long after they were taken, so the map must stay correct under any fusion order. Three rules apply.
\emph{Carving}: if a frame sees a surface more than $\max(12\,\text{mm},\,3.5\,\sigma)$ behind a surfel on the same ray, the surfel is removed, provided it was last observed no later than that frame.
\emph{Vacating}: when the robot picks up or moves a tracked object, the region it occupied is cleared and remembered together with the step.
\emph{Veto}: a frame fused late contributes no point inside a region vacated after it was taken, nor any point that a newer fused view has seen through.
Newer evidence therefore always overrides older evidence, and a departed object is not restored by an old frame. The gap in front of the rack in \cref{fig:teaser} is such a vacated region.

\textbf{Trust.}
Stereo compares two exposures taken at different times, so anything that moved between them, such as the other arm or what it carries, is triangulated at a wrong place.
A surfel is \emph{trusted} if $n_i \ge 2$, or if its single frame was taken \emph{at rest} ($a_i$ set): between the paired exposures no joint of the other arm moved by more than $3$\,mrad, no gripper opening changed by more than $1$\,mm, and the fixed head camera saw no change at the surfel's location.
Queries return trusted surfels only, unless asked otherwise, and report how many untrusted ones were withheld. In the recorded map of \cref{fig:teaser}, the points seen in a single frame trace the arms as they moved through the scene, and the points seen at least twice do not.

\textbf{Occlusion and the unknown.}
No rule adds a point that was not measured. A region behind an object, inside a container or under the arm contains no surfel until some view observes it, and remains empty in everything derived from the map.
Where an object has been outlined in two or more cameras but not yet scanned, the controller can offer the hull of its silhouettes \citep{laurentini1994visualhull}; that hull is labelled as an outer bound with a coarse uncertainty and is never stored as surfels.
Before any wrist view exists, a position inferred from the head image and the table plane carries an uncertainty of $35$\,mm, which marks it as a coarse prior.

\subsection{What the Controller Computes}
\label{sec:controller}

The controller uses $\mathcal{M}$ whenever a primitive needs geometry, without involving the planner.

\textbf{Motion.}
A height field over the table is derived from surfels confirmed by at least two frames. Before a free-space move, the swept volume of the arm, gripper and held object is tested against it; if the straight path would pass through mapped geometry that the gripper touches at neither end, the move is replaced by one that lifts, traverses and descends, and the result reports the detour.
On request, clusters of surfels also serve as obstacles in exact distance queries against the arm links \citep{gilbert1988gjk}.

\textbf{Object geometry.}
An object is selected by a text-prompted segmentation mask \citep{carion2025sam3,ravi2024sam2}. A mask is a cone in space, so the controller clusters the surfels inside the cone and keeps the cluster that is nearest along the camera rays, discarding what stands behind the object.
From these points it computes the extent, principal axes, top and bottom heights, a rim circle with the fraction of the circumference actually observed, and the direction of a protrusion such as a handle. It also corrects the centre of a one-sided view with the head-camera silhouette, since a camera that sees only the near surface would otherwise place the centre too close to itself.
An earlier estimate of an object's position is replaced by the map-derived one only when the map is at least three times more precise.

\textbf{Held objects.}
When the jaws close on an object, its points are frozen in the gripper frame, after checking that their width between the pads agrees with the measured jaw opening. The held shape then moves rigidly with the gripper, so its lowest point or tip at any planned pose is available to placing and insertion, and it is flagged if the object later shifts in the grasp.

\textbf{Preview and verification.}
The controller can dry-run a multi-step sequence of motions, grasps and placements against $\mathcal{M}$---propagating arm pose, jaw opening and rigid load---and check grasp closure and opening clearances geometrically before execution. Because previews are static, they do not model friction or settling; a shifted load is re-measured and re-bound before further guarded motion.

\subsection{What the Planner Sees}
\label{sec:planner}

\begin{figure*}[t]
\centering
\includegraphics[scale=1]{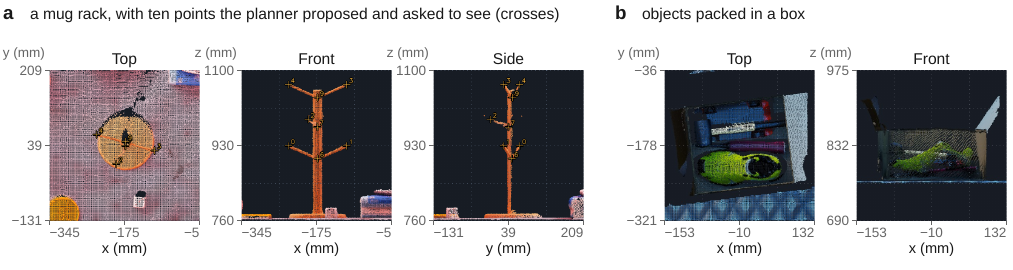}
\vskip -0.08in
\caption{\textbf{What the planner sees when it asks for geometry} (recorded views). Each panel is a projection of measured points in world millimetres; dark means not observed. \textbf{(a)}~The mug rack of the episode in \cref{fig:teaser}, from points observed in its first 36 control steps. The planner proposed ten 3D points, the tips and roots of the pegs, and had them drawn into all three views to check them against the measured surface. \textbf{(b)}~A later turn of another episode (GPT-6.3 Astra planner, full score): a shoe, a mallet and two smaller objects inside a box, from points observed at that step only.}
\label{fig:planner}
\vskip -0.1in
\end{figure*}

The planner never receives the map as a whole. It sees four things, and all of them carry provenance.

\textbf{A standing summary.}
Every turn's text record states the size of the map, the number of frames fused, the mean $\sigma_i$, and how many surfels are withheld as untrusted; each tracked object is listed with the step of its last estimate, its uncertainty, the source of its depth, and how much of it the map holds (points, frames per point, viewing sectors). Objects that may have moved are listed separately as needing re-measurement.

\textbf{Measurements.}
Localising an object by a text prompt returns its box, uncertainty and a brief of its surfels, or states that no wrist camera has seen it yet. A point-cloud query for an object, a mask or a metric box returns positions, colours, $\sigma_i$, $n_i$ and the derived geometry of \cref{sec:controller}, together with the \emph{source} of the answer: fused stereo, silhouette hull, or none.
An object visible to the head camera and a wrist camera at once is triangulated from the two rays, and the planner can triangulate any feature it picks out in saved images, receiving the ray residuals with the point.

\textbf{Metric views.}
The planner can request top, front and side orthographic projections of the trusted surfels inside a cube it specifies (\cref{fig:planner}). The axes are world millimetres, points are never joined across gaps, and space without points is drawn dark. The planner may restrict the view to surfels observed since a given step and may pass 3D points of its own, such as a candidate grasp, which are drawn in all three views so that it can check a hypothesis against the measured surfaces.

\textbf{Consequences of actions.}
Motion results state whether a path was re-routed over mapped geometry, and after a release the planner receives before-and-after crops of the head view at the release location, with recent surface measurements if any exist and an explicit statement when the location is occluded.

The planner in turn directs perception. Within a single turn, it may issue multiple read-only queries in a persistent workspace---prompting for an object, inspecting calibrated historical views, requesting a metric view or dry-running a motion sequence---without consuming control steps, before returning the final program that acts on the robot (\cref{app:implementation}).
The same task-agnostic system prompt is used for every episode.
At the start of an episode the controller also retrieves official demonstrations that match the instruction and condenses them into an abstract description (which arm acts, in what order, with which kind of motion and signed wrist orientation) and a sheet of keyframes; no demonstrated position or action sequence is stored or replayed, and every target is perceived in the live scene.

\section{Experiments}
\label{sec:experiments}

\subsection{Setup}
\label{sec:setup}

\textbf{Benchmark and metric.}
RoboDojo \citep{chen2026robodojo} evaluates bimanual tabletop manipulation in simulation on ARX X5 arms.
We use the \PairedTasks{} tasks of its Agent Track outside the open category: \TasksGen{} generalization tasks (standard and randomised scenes) and \TasksStd{} precision, long-horizon and memory tasks.
Each episode receives a graded score between 0 and 100 from the official checker, which is distinct from binary success.
We aggregate as the benchmark does: episodes are averaged within a task, tasks within a stratum, and the overall score weights generalization (the mean of its standard and random strata), precision, long-horizon and memory equally, on the single evaluation seed that the Agent Track prescribes \citep{robodojo2026protocol}.

\textbf{Planners.}
We evaluate Uni-MapX with two planners, GPT-6.3 Astra (High) and Gemini 4 Neon (High), which we call \astra{} and \neon{}.
The two configurations share the perception service, the controller and the system prompt, differing only in the planner.

\textbf{Scope.}
Both \astra{} and \neon{} are evaluated on the first \PairedLayoutsWord{} valid layouts of every task (\PairedEpisodes{} episodes per planner), with fixed configurations in which every episode starts from an empty map and nothing is carried over between episodes.
\Cref{app:protocol} gives the evaluation protocol and coverage, and \cref{app:limitations} discusses limitations.

\begin{table}[t]
\caption{\textbf{Uni-MapX on RoboDojo} (graded score, 0--100; first \PairedLayoutsWord{} valid layouts per task under the same perception and control). Gen averages the standard and random generalization strata; open tasks are excluded. \Cref{tab:coverage} gives all strata and binary success rates.}
\label{tab:local}
\centering
\small
\setlength{\tabcolsep}{5pt}
\begin{tabular}{@{}lrrrrr@{}}
\toprule
Planner & Gen & Prec & Long & Mem & Overall \\
\midrule
GPT-6.3 Astra & \textbf{99.33} & 95.00 & \textbf{100.00} & 100.00 & \textbf{98.58} \\
Gemini 4 Neon & 83.58 & \textbf{97.50} & 88.38 & 100.00 & 92.36 \\
\bottomrule
\end{tabular}

\vskip -0.1in
\end{table}

\subsection{Results: Across Dimensions and Planners}
\label{sec:results}

\Cref{tab:local} gives the scores.
With \astra{}, Uni-MapX obtains \AstraOverall{} overall (\AstraSuccessRate{}\% success, \AstraSuccessCount{}/\PairedEpisodes{}), reaching 100 on \AstraFullTasks{}/\PairedTasks{} tasks: \AstraLong{} on long-horizon, \AstraMem{} on memory, \AstraGen{} on generalization (dropping only \AstraGenDrop{} points from standard \AstraGenS{} to randomised \AstraGenR{}) and \AstraPrec{} on precision (\AstraPrecSuccessRate{}\% success).
Only \AstraFailCount{} episodes fall short of 100---two of \task{play\us Xylophone} and one of \task{store\us laptop\us and\us headphones\us random} (\cref{app:failures}).

Sharing one metric map drives both generalization and contact accuracy.
In randomised scenes, unfamiliar rooms, table textures and distractors alter raw pixels, yet the map retains only measured surfaces in robot coordinates and clears moved objects.
In precision tasks---plugging, insertion, fastening, coin deposit, xylophone striking, pouring and stacking---the controller measures receiving features with stated uncertainty, freezes the grasped part in the gripper frame so its tip is placed directly (\cref{sec:controller}), and lets the planner preview the sequence or request a closer view (\cref{sec:planner}).

\begin{figure*}[t]
\centering
\includegraphics[scale=1]{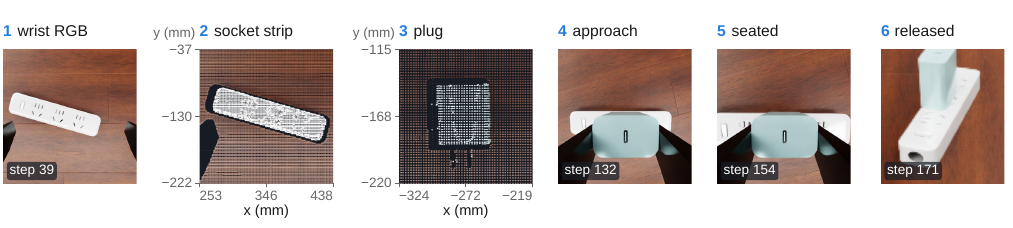}
\vskip -0.08in
\caption{\textbf{From measurement to insertion: one recorded episode of the precision task \task{plug\us in\us charger}} (\astra{} planner, full score). \textbf{1}~The right wrist camera sees the socket strip. \textbf{2,\,3}~The planner receives top views of the strip and of the plug, with its two prongs, as measured points in world millimetres. \textbf{4--6}~After a handover the plug is brought over the strip, seated and released. Panels 2 and 3 are recorded projections; the others are camera images of the same episode.}
\label{fig:charger}
\vskip -0.1in
\end{figure*}

\Cref{fig:charger} follows one such episode from the first measurement to the seated plug.
The socket strip and the plug are each measured once from wrist motion, as point sets whose extent, orientation and prongs can be read in millimetres, and the insertion is then planned in the frame in which both were measured.

\textbf{A second planner.}
Replacing \astra{} with \neon{} alone yields \NeonOverall{} overall (\NeonSuccessRate{}\% success, \NeonFullTasks{}/\PairedTasks{} tasks at 100) and \NeonPrec{} on precision (\NeonPrecSuccessRate{}\% success), dropping only \NeonGenDrop{} points from standard (\NeonGenS{}) to randomised (\NeonGenR{}) generalization (\cref{tab:coverage}).
\neon{} edges ahead on precision while \astra{} leads on generalization and long-horizon tasks, leaving an overall gap of \PairedGap{} points.
On the \SharedEpisodes{} identical layouts, \astra{} wins \PairedWins{}, \neon{} wins \PairedLosses{}, and \PairedTies{} tie (\cref{app:tasks}), showing that the gains stem from the shared metric state and interface rather than one model.

\subsection{Comparison with the Public Leaderboard}
\label{sec:context}

\begin{table}[t]
\caption{\textbf{Comparison with the RoboDojo Agent board.} The \RefMainRows{} highest entries of the official RoboDojo Agent leaderboard and the benchmark team's reference agent (cached \RefCacheDate{}; all \RefRows{} entries in \cref{app:reference}), shown alongside Uni-MapX from \cref{tab:local}. Avg.\ is the average without open tasks. $^{*}$: marked by the site as having documented rule differences and shown unranked. See \cref{app:protocol} for our evaluation protocol.}
\label{tab:reference}
\centering
\small
\setlength{\tabcolsep}{4pt}
\begin{tabular}{@{}llrr@{}}
\toprule
Solution & Agent & Prec & Avg. \\
\midrule
\textbf{Uni-MapX (ours)} & \textbf{GPT-6.3 Astra} & 95.00 & \textbf{98.58} \\
\textbf{Uni-MapX (ours)} & \textbf{Gemini 4 Neon} & \textbf{97.50} & 92.36 \\
HexaShell$^{*}$ & GPT-6.2 Astra & 86.44 & 89.80 \\
HyperBrain-RSI$^{*}$ & GPT-6.2 Astra & 85.24 & 89.70 \\
HERON-WorldRUA & GPT-6.2 Astra & 81.23 & 85.87 \\
Mibot-RUA$^{*}$ & GPT-6 Astra & 76.39 & 83.94 \\
PyRUA-REAL$^{*}$ & GPT-6 Astra & 93.04 & 81.42 \\
BennuFork$^{*}$ & MiMo-V2.6-Pro & 90.62 & 80.09 \\
SOLVE$^{*}$ & GPT-6 Astra & 83.59 & 79.50 \\
ME\_Brain\_RSI$^{*}$ & GPT-6 Astra & 83.69 & 76.89 \\
\multicolumn{4}{@{}l}{\quad$\cdots$} \\
GPT-6 Astra & GPT-6 Astra & 12.65 & 27.63 \\
\bottomrule
\end{tabular}

\vskip -0.1in
\end{table}

\Cref{tab:reference} compares these scores with the Agent board of the official RoboDojo leaderboard \citep{robodojo2026leaderboard}, where \RefStarred{} of the \RefRows{} entries carry the site's $^{*}$ marker for documented rule differences (\cref{app:protocol,app:reference} give the full protocol and board details).
\astra{} scores \AstraMinusRefTop{} points above the highest listed entry, \RefTopName{}$^{*}$ (\RefTopScore{}), and \AstraMinusRefUnstarred{} above the highest unstarred entry, \RefUnstarredTopName{} (\RefUnstarredTopScore{}).
\neon{} likewise exceeds \RefTopName{}$^{*}$ by \NeonMinusRefTop{} points, outperforming all \RefRows{} listed entries.
On precision, \astra{} (\AstraPrec{}) and \neon{} (\NeonPrec{}) surpass the highest board entry, \RefMaxPrecName{}$^{*}$ (\RefMaxPrec{}), by \AstraPrecMinusRefMaxPrec{} and \NeonPrecMinusRefMaxPrec{} points.
Uni-MapX uses one prompt and one controller across all tasks; besides the instruction, its only task-dependent input is the demonstration summary condensed at episode start (\cref{sec:planner}).

\subsection{Geometry in Recorded Episodes}
\label{sec:qualitative}

To see how the map operates in practice, we inspect recorded episodes.

\textbf{The map is measured structure.}
The centre of \cref{fig:teaser} is drawn from the stored surfels of one episode and nothing else.
Thin parts such as the pegs of the mug rack, the rim of a mug and the keys of a toy keyboard are placed in metric 3D, although no depth sensor observed them.

\textbf{The unknown is preserved.}
The same map is empty wherever no wrist view looked: beyond the far objects, and on the hidden sides of the boxes.
Nothing is interpolated across these gaps, so a planner that needs such a region has to request another view.

\textbf{The map follows the scene.}
At the start of that episode three mugs stand on the table (\cref{fig:teaser}, left).
By the end the robot has moved them to the rack, and the places they left are empty in the map: the controller cleared them when it picked the mugs up, and no old frame restored them.

\textbf{The planner checks its hypotheses against measurement.}
In \cref{fig:planner}a the planner has proposed 3D points for the tips and roots of the rack's pegs and sees them drawn into the measured views before it commits to a motion.
\Cref{fig:planner}b shows the inside of a packed box at one step, the walls and the objects resolved from above and from the front.

\section{Conclusion}
\label{sec:conclusion}

Uni-MapX gives a robot-use agent a shared metric state built online from RGB wrist motion---tracking uncertainty, discarding stale geometry and leaving the unseen empty---for the controller to compute and preview on and the planner to query.
On RoboDojo, it scores \AstraOverall{} with GPT-6.3 Astra and \NeonOverall{} with Gemini 4 Neon, with both planners exceeding every entry on the public Agent board in overall score and precision.
This single explicit map opens a direct path to articulated-object tracking, open-vocabulary tasks and physical-arm deployment.

\section*{Acknowledgements}

This work was supported by ZJU-IAT-UniX Embodied Intelligence Laboratory.

\clearpage
{\setlength{\bibsep}{0.2pt plus 0.1ex}
\bibliography{references}}
\bibliographystyle{icml2027}

\newpage
\appendix
\crefalias{section}{appendix}
\onecolumn
\raggedbottom

\section{Evaluation Protocol and Coverage}
\label{app:protocol}

\textbf{Sampled layouts.}
For every task we evaluate the first \PairedLayoutsWord{} valid layout indices, skipping layouts excluded as unstable by the simulator: \AstraExcludedLayouts{} layouts across \AstraAdvancedTasks{} tasks for \astra{} (\AstraAdvancedTaskList{}), and \NeonExcludedLayouts{} across \NeonAdvancedTasks{} tasks for \neon{} (which additionally skipped layout 4 on \task{store\us laptop\us and\us headphones\us random}, taking layout 5).
This yields \PairedEpisodes{} episodes per planner, with \SharedEpisodes{} identical layouts used for head-to-head counts.
Because layouts are ordered by index, we report per-round sensitivity in \cref{app:sensitivity}.
During the \astra{} run, \AstraRerunCount{} episodes affected by a perception-service outage were rerun on the same layouts; the rerun records are reported.

\begin{table}[H]
\caption{\textbf{Coverage of the local runs.} Graded scores and binary success rates across the \PairedEpisodes{} episodes per planner (first \PairedLayoutsWord{} valid layouts per task).}
\label{tab:coverage}
\centering
\small
\begin{tabular}{@{}lrrrrrrrrr@{}}
\toprule
Planner & Episodes & Success & Gen-S & Gen-R & Gen & Prec & Long & Mem & Overall \\
\midrule
\astra{} & 230 & 98.7\% & 100.00 & 98.67 & 99.33 & 95.00 & 100.00 & 100.00 & 98.58 \\
\neon{} & 230 & 86.1\% & 84.33 & 82.83 & 83.58 & 97.50 & 88.38 & 100.00 & 92.36 \\
\midrule
Difference & & & +15.67 & +15.83 & +15.75 & $-$2.50 & +11.63 & 0.00 & +6.22 \\
\bottomrule
\end{tabular}

\end{table}

\section{Limitations}
\label{app:limitations}

\textbf{Perception and hardware.} Motion stereo requires parallax and surface texture and assumes that the scene is static between paired exposures apart from violations detected by the trust rule; transparent or strongly specular objects were not studied, and articulated or deformable objects are represented only as the rigid surfaces last observed. Camera poses rely on forward kinematics and nominal calibration, which a physical robot must match, and querying a large language model at every turn incurs multi-second latency.
\textbf{Evaluation and ablations.} All results come from local simulation on the single prescribed seed (\PairedLayoutsWord{} valid layouts per task; \cref{app:protocol}). Fine-grained ablations isolating the surfel map, manipulation primitives and demonstration summaries are left to future work.

\section{Per-Task Results}
\label{app:tasks}

\begin{figure}[H]
\centering
\includegraphics[scale=1]{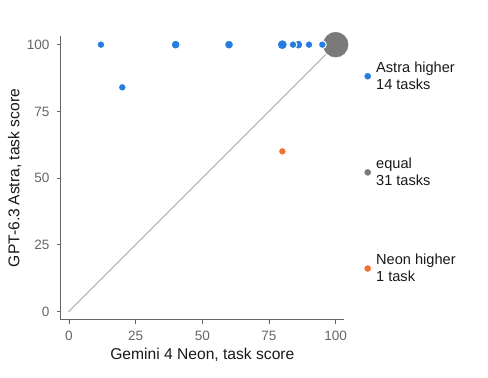}
\caption{\textbf{Task scores of the two planners on the sampled layouts.} Each point is one of the \PairedTasks{} tasks; marker area grows with the number of coincident tasks.}
\label{fig:tasks}
\end{figure}

\Cref{tab:tasks} lists every task with the episode scores of both planners on the sampled layouts. \Cref{tab:wtl} gives success rates across all \PairedEpisodes{} episodes per planner and counts head-to-head outcomes on the \SharedEpisodes{} identical layouts: \astra{} higher in \PairedWins{}, \neon{} in \PairedLosses{}, with \PairedTies{} ties. By task mean (\cref{fig:tasks}), \astra{} is higher on \TaskWins{} tasks, \neon{} on \TaskLosses{}, and \TaskTies{} are equal.

\begin{table}[H]
\caption{\textbf{Per-task scores.} Episode scores on the first \PairedLayoutsWord{} valid layouts of each task (columns 1--\PairedLayouts{}; full scores in grey) and their mean, for both planners. $^{\dagger}$: layout 5; see \cref{app:protocol}.}
\label{tab:tasks}
\centering
\footnotesize
\setlength{\tabcolsep}{4.0pt}
\renewcommand{\arraystretch}{0.90}
\begin{tabular}{@{}lrrrrrr@{\hspace{12pt}}rrrrrr@{}}
\toprule
 & \multicolumn{6}{c}{\astra{}} & \multicolumn{6}{c}{\neon{}} \\
\cmidrule(lr){2-7}\cmidrule(l){8-13}
Task & 1 & 2 & 3 & 4 & 5 & Mean & 1 & 2 & 3 & 4 & 5 & Mean \\
\midrule
\multicolumn{13}{@{}l}{\emph{Generalization, standard}} \\
\texttt{push\_T} & \textcolor{black!45}{100} & \textcolor{black!45}{100} & \textcolor{black!45}{100} & \textcolor{black!45}{100} & \textcolor{black!45}{100} & 100.0 & \textcolor{black!45}{100} & \textcolor{black!45}{100} & \textcolor{black!45}{100} & \textcolor{black!45}{100} & \textcolor{black!45}{100} & 100.0 \\
\texttt{store\_laptop\_and\_headphones} & \textcolor{black!45}{100} & \textcolor{black!45}{100} & \textcolor{black!45}{100} & \textcolor{black!45}{100} & \textcolor{black!45}{100} & 100.0 & 0 & 20 & 20 & 20 & 0 & 12.0 \\
\texttt{sort\_nesting\_dolls\_by\_size} & \textcolor{black!45}{100} & \textcolor{black!45}{100} & \textcolor{black!45}{100} & \textcolor{black!45}{100} & \textcolor{black!45}{100} & 100.0 & \textcolor{black!45}{100} & \textcolor{black!45}{100} & \textcolor{black!45}{100} & \textcolor{black!45}{100} & \textcolor{black!45}{100} & 100.0 \\
\texttt{stack\_bowls} & \textcolor{black!45}{100} & \textcolor{black!45}{100} & \textcolor{black!45}{100} & \textcolor{black!45}{100} & \textcolor{black!45}{100} & 100.0 & \textcolor{black!45}{100} & \textcolor{black!45}{100} & \textcolor{black!45}{100} & \textcolor{black!45}{100} & \textcolor{black!45}{100} & 100.0 \\
\texttt{pack\_objects\_into\_box} & \textcolor{black!45}{100} & \textcolor{black!45}{100} & \textcolor{black!45}{100} & \textcolor{black!45}{100} & \textcolor{black!45}{100} & 100.0 & 50 & \textcolor{black!45}{100} & \textcolor{black!45}{100} & \textcolor{black!45}{100} & 50 & 80.0 \\
\texttt{hang\_mugs} & \textcolor{black!45}{100} & \textcolor{black!45}{100} & \textcolor{black!45}{100} & \textcolor{black!45}{100} & \textcolor{black!45}{100} & 100.0 & \textcolor{black!45}{100} & \textcolor{black!45}{100} & \textcolor{black!45}{100} & \textcolor{black!45}{100} & \textcolor{black!45}{100} & 100.0 \\
\texttt{arrange\_largest\_number} & \textcolor{black!45}{100} & \textcolor{black!45}{100} & \textcolor{black!45}{100} & \textcolor{black!45}{100} & \textcolor{black!45}{100} & 100.0 & \textcolor{black!45}{100} & \textcolor{black!45}{100} & \textcolor{black!45}{100} & \textcolor{black!45}{100} & \textcolor{black!45}{100} & 100.0 \\
\texttt{make\_toast} & \textcolor{black!45}{100} & \textcolor{black!45}{100} & \textcolor{black!45}{100} & \textcolor{black!45}{100} & \textcolor{black!45}{100} & 100.0 & \textcolor{black!45}{100} & \textcolor{black!45}{100} & \textcolor{black!45}{100} & \textcolor{black!45}{100} & \textcolor{black!45}{100} & 100.0 \\
\texttt{fold\_clothes} & \textcolor{black!45}{100} & \textcolor{black!45}{100} & \textcolor{black!45}{100} & \textcolor{black!45}{100} & \textcolor{black!45}{100} & 100.0 & \textcolor{black!45}{100} & \textcolor{black!45}{100} & \textcolor{black!45}{100} & \textcolor{black!45}{100} & \textcolor{black!45}{100} & 100.0 \\
\texttt{stack\_blocks} & \textcolor{black!45}{100} & \textcolor{black!45}{100} & \textcolor{black!45}{100} & \textcolor{black!45}{100} & \textcolor{black!45}{100} & 100.0 & \textcolor{black!45}{100} & \textcolor{black!45}{100} & \textcolor{black!45}{100} & \textcolor{black!45}{100} & \textcolor{black!45}{100} & 100.0 \\
\texttt{pour\_liquid\_into\_cup} & \textcolor{black!45}{100} & \textcolor{black!45}{100} & \textcolor{black!45}{100} & \textcolor{black!45}{100} & \textcolor{black!45}{100} & 100.0 & \textcolor{black!45}{100} & \textcolor{black!45}{100} & 0 & \textcolor{black!45}{100} & \textcolor{black!45}{100} & 80.0 \\
\texttt{sweep\_blocks} & \textcolor{black!45}{100} & \textcolor{black!45}{100} & \textcolor{black!45}{100} & \textcolor{black!45}{100} & \textcolor{black!45}{100} & 100.0 & 0 & 0 & \textcolor{black!45}{100} & 0 & \textcolor{black!45}{100} & 40.0 \\
\midrule
\multicolumn{13}{@{}l}{\emph{Generalization, random}} \\
\texttt{stack\_blocks\_random} & \textcolor{black!45}{100} & \textcolor{black!45}{100} & \textcolor{black!45}{100} & \textcolor{black!45}{100} & \textcolor{black!45}{100} & 100.0 & \textcolor{black!45}{100} & \textcolor{black!45}{100} & \textcolor{black!45}{100} & \textcolor{black!45}{100} & \textcolor{black!45}{100} & 100.0 \\
\texttt{sort\_nesting\_dolls\_by\_size\_random} & \textcolor{black!45}{100} & \textcolor{black!45}{100} & \textcolor{black!45}{100} & \textcolor{black!45}{100} & \textcolor{black!45}{100} & 100.0 & \textcolor{black!45}{100} & \textcolor{black!45}{100} & \textcolor{black!45}{100} & \textcolor{black!45}{100} & \textcolor{black!45}{100} & 100.0 \\
\texttt{stack\_bowls\_random} & \textcolor{black!45}{100} & \textcolor{black!45}{100} & \textcolor{black!45}{100} & \textcolor{black!45}{100} & \textcolor{black!45}{100} & 100.0 & \textcolor{black!45}{100} & \textcolor{black!45}{100} & \textcolor{black!45}{100} & \textcolor{black!45}{100} & \textcolor{black!45}{100} & 100.0 \\
\texttt{arrange\_largest\_number\_random} & \textcolor{black!45}{100} & \textcolor{black!45}{100} & \textcolor{black!45}{100} & \textcolor{black!45}{100} & \textcolor{black!45}{100} & 100.0 & \textcolor{black!45}{100} & \textcolor{black!45}{100} & \textcolor{black!45}{100} & \textcolor{black!45}{100} & \textcolor{black!45}{100} & 100.0 \\
\texttt{pack\_objects\_into\_box\_random} & \textcolor{black!45}{100} & \textcolor{black!45}{100} & \textcolor{black!45}{100} & \textcolor{black!45}{100} & \textcolor{black!45}{100} & 100.0 & \textcolor{black!45}{100} & 25 & 25 & \textcolor{black!45}{100} & 50 & 60.0 \\
\texttt{push\_T\_random} & \textcolor{black!45}{100} & \textcolor{black!45}{100} & \textcolor{black!45}{100} & \textcolor{black!45}{100} & \textcolor{black!45}{100} & 100.0 & \textcolor{black!45}{100} & \textcolor{black!45}{100} & \textcolor{black!45}{100} & \textcolor{black!45}{100} & 0 & 80.0 \\
\texttt{store\_laptop\_and\_headphones\_random} & \textcolor{black!45}{100} & \textcolor{black!45}{100} & 20 & \textcolor{black!45}{100} & \textcolor{black!45}{100} & 84.0 & 20 & 20 & 20 & 20 & 20$^{\dagger}$ & 20.0 \\
\texttt{fold\_clothes\_random} & \textcolor{black!45}{100} & \textcolor{black!45}{100} & \textcolor{black!45}{100} & \textcolor{black!45}{100} & \textcolor{black!45}{100} & 100.0 & 20 & \textcolor{black!45}{100} & \textcolor{black!45}{100} & \textcolor{black!45}{100} & \textcolor{black!45}{100} & 84.0 \\
\texttt{sweep\_blocks\_random} & \textcolor{black!45}{100} & \textcolor{black!45}{100} & \textcolor{black!45}{100} & \textcolor{black!45}{100} & \textcolor{black!45}{100} & 100.0 & 0 & 0 & \textcolor{black!45}{100} & \textcolor{black!45}{100} & \textcolor{black!45}{100} & 60.0 \\
\texttt{make\_toast\_random} & \textcolor{black!45}{100} & \textcolor{black!45}{100} & \textcolor{black!45}{100} & \textcolor{black!45}{100} & \textcolor{black!45}{100} & 100.0 & \textcolor{black!45}{100} & \textcolor{black!45}{100} & \textcolor{black!45}{100} & 50 & \textcolor{black!45}{100} & 90.0 \\
\texttt{hang\_mugs\_random} & \textcolor{black!45}{100} & \textcolor{black!45}{100} & \textcolor{black!45}{100} & \textcolor{black!45}{100} & \textcolor{black!45}{100} & 100.0 & \textcolor{black!45}{100} & \textcolor{black!45}{100} & \textcolor{black!45}{100} & \textcolor{black!45}{100} & \textcolor{black!45}{100} & 100.0 \\
\texttt{pour\_liquid\_into\_cup\_random} & \textcolor{black!45}{100} & \textcolor{black!45}{100} & \textcolor{black!45}{100} & \textcolor{black!45}{100} & \textcolor{black!45}{100} & 100.0 & \textcolor{black!45}{100} & \textcolor{black!45}{100} & \textcolor{black!45}{100} & \textcolor{black!45}{100} & \textcolor{black!45}{100} & 100.0 \\
\midrule
\multicolumn{13}{@{}l}{\emph{Precision}} \\
\texttt{pour\_balls\_into\_vase} & \textcolor{black!45}{100} & \textcolor{black!45}{100} & \textcolor{black!45}{100} & \textcolor{black!45}{100} & \textcolor{black!45}{100} & 100.0 & \textcolor{black!45}{100} & \textcolor{black!45}{100} & \textcolor{black!45}{100} & \textcolor{black!45}{100} & \textcolor{black!45}{100} & 100.0 \\
\texttt{play\_Xylophone} & 0 & \textcolor{black!45}{100} & \textcolor{black!45}{100} & 0 & \textcolor{black!45}{100} & 60.0 & \textcolor{black!45}{100} & \textcolor{black!45}{100} & \textcolor{black!45}{100} & \textcolor{black!45}{100} & 0 & 80.0 \\
\texttt{plug\_in\_charger} & \textcolor{black!45}{100} & \textcolor{black!45}{100} & \textcolor{black!45}{100} & \textcolor{black!45}{100} & \textcolor{black!45}{100} & 100.0 & \textcolor{black!45}{100} & \textcolor{black!45}{100} & \textcolor{black!45}{100} & \textcolor{black!45}{100} & \textcolor{black!45}{100} & 100.0 \\
\texttt{insert\_key} & \textcolor{black!45}{100} & \textcolor{black!45}{100} & \textcolor{black!45}{100} & \textcolor{black!45}{100} & \textcolor{black!45}{100} & 100.0 & \textcolor{black!45}{100} & \textcolor{black!45}{100} & \textcolor{black!45}{100} & \textcolor{black!45}{100} & \textcolor{black!45}{100} & 100.0 \\
\texttt{deposit\_coin} & \textcolor{black!45}{100} & \textcolor{black!45}{100} & \textcolor{black!45}{100} & \textcolor{black!45}{100} & \textcolor{black!45}{100} & 100.0 & \textcolor{black!45}{100} & \textcolor{black!45}{100} & \textcolor{black!45}{100} & \textcolor{black!45}{100} & \textcolor{black!45}{100} & 100.0 \\
\texttt{fasten\_screws} & \textcolor{black!45}{100} & \textcolor{black!45}{100} & \textcolor{black!45}{100} & \textcolor{black!45}{100} & \textcolor{black!45}{100} & 100.0 & \textcolor{black!45}{100} & \textcolor{black!45}{100} & \textcolor{black!45}{100} & \textcolor{black!45}{100} & \textcolor{black!45}{100} & 100.0 \\
\texttt{build\_tower} & \textcolor{black!45}{100} & \textcolor{black!45}{100} & \textcolor{black!45}{100} & \textcolor{black!45}{100} & \textcolor{black!45}{100} & 100.0 & \textcolor{black!45}{100} & \textcolor{black!45}{100} & \textcolor{black!45}{100} & \textcolor{black!45}{100} & \textcolor{black!45}{100} & 100.0 \\
\texttt{insert\_tubes} & \textcolor{black!45}{100} & \textcolor{black!45}{100} & \textcolor{black!45}{100} & \textcolor{black!45}{100} & \textcolor{black!45}{100} & 100.0 & \textcolor{black!45}{100} & \textcolor{black!45}{100} & \textcolor{black!45}{100} & \textcolor{black!45}{100} & \textcolor{black!45}{100} & 100.0 \\
\midrule
\multicolumn{13}{@{}l}{\emph{Long-horizon}} \\
\texttt{fill\_egg\_holder} & \textcolor{black!45}{100} & \textcolor{black!45}{100} & \textcolor{black!45}{100} & \textcolor{black!45}{100} & \textcolor{black!45}{100} & 100.0 & \textcolor{black!45}{100} & 0 & 0 & \textcolor{black!45}{100} & 0 & 40.0 \\
\texttt{classify\_objects} & \textcolor{black!45}{100} & \textcolor{black!45}{100} & \textcolor{black!45}{100} & \textcolor{black!45}{100} & \textcolor{black!45}{100} & 100.0 & \textcolor{black!45}{100} & \textcolor{black!45}{100} & \textcolor{black!45}{100} & \textcolor{black!45}{100} & \textcolor{black!45}{100} & 100.0 \\
\texttt{organize\_table} & \textcolor{black!45}{100} & \textcolor{black!45}{100} & \textcolor{black!45}{100} & \textcolor{black!45}{100} & \textcolor{black!45}{100} & 100.0 & \textcolor{black!45}{100} & \textcolor{black!45}{100} & 75 & \textcolor{black!45}{100} & \textcolor{black!45}{100} & 95.0 \\
\texttt{put\_bottles\_into\_dustbin} & \textcolor{black!45}{100} & \textcolor{black!45}{100} & \textcolor{black!45}{100} & \textcolor{black!45}{100} & \textcolor{black!45}{100} & 100.0 & \textcolor{black!45}{100} & \textcolor{black!45}{100} & \textcolor{black!45}{100} & \textcolor{black!45}{100} & \textcolor{black!45}{100} & 100.0 \\
\texttt{fill\_pen\_holder} & \textcolor{black!45}{100} & \textcolor{black!45}{100} & \textcolor{black!45}{100} & \textcolor{black!45}{100} & \textcolor{black!45}{100} & 100.0 & 90 & \textcolor{black!45}{100} & \textcolor{black!45}{100} & 40 & \textcolor{black!45}{100} & 86.0 \\
\texttt{play\_tic\_tac\_toe} & \textcolor{black!45}{100} & \textcolor{black!45}{100} & \textcolor{black!45}{100} & \textcolor{black!45}{100} & \textcolor{black!45}{100} & 100.0 & \textcolor{black!45}{100} & \textcolor{black!45}{100} & \textcolor{black!45}{100} & \textcolor{black!45}{100} & \textcolor{black!45}{100} & 100.0 \\
\texttt{play\_stacking\_toy} & \textcolor{black!45}{100} & \textcolor{black!45}{100} & \textcolor{black!45}{100} & \textcolor{black!45}{100} & \textcolor{black!45}{100} & 100.0 & \textcolor{black!45}{100} & 30 & \textcolor{black!45}{100} & \textcolor{black!45}{100} & \textcolor{black!45}{100} & 86.0 \\
\texttt{make\_kong} & \textcolor{black!45}{100} & \textcolor{black!45}{100} & \textcolor{black!45}{100} & \textcolor{black!45}{100} & \textcolor{black!45}{100} & 100.0 & \textcolor{black!45}{100} & \textcolor{black!45}{100} & \textcolor{black!45}{100} & \textcolor{black!45}{100} & \textcolor{black!45}{100} & 100.0 \\
\midrule
\multicolumn{13}{@{}l}{\emph{Memory}} \\
\texttt{press\_by\_number} & \textcolor{black!45}{100} & \textcolor{black!45}{100} & \textcolor{black!45}{100} & \textcolor{black!45}{100} & \textcolor{black!45}{100} & 100.0 & \textcolor{black!45}{100} & \textcolor{black!45}{100} & \textcolor{black!45}{100} & \textcolor{black!45}{100} & \textcolor{black!45}{100} & 100.0 \\
\texttt{match\_and\_pick\_from\_conveyor} & \textcolor{black!45}{100} & \textcolor{black!45}{100} & \textcolor{black!45}{100} & \textcolor{black!45}{100} & \textcolor{black!45}{100} & 100.0 & \textcolor{black!45}{100} & \textcolor{black!45}{100} & \textcolor{black!45}{100} & \textcolor{black!45}{100} & \textcolor{black!45}{100} & 100.0 \\
\texttt{swap\_blocks} & \textcolor{black!45}{100} & \textcolor{black!45}{100} & \textcolor{black!45}{100} & \textcolor{black!45}{100} & \textcolor{black!45}{100} & 100.0 & \textcolor{black!45}{100} & \textcolor{black!45}{100} & \textcolor{black!45}{100} & \textcolor{black!45}{100} & \textcolor{black!45}{100} & 100.0 \\
\texttt{imitate\_sorting\_sequence} & \textcolor{black!45}{100} & \textcolor{black!45}{100} & \textcolor{black!45}{100} & \textcolor{black!45}{100} & \textcolor{black!45}{100} & 100.0 & \textcolor{black!45}{100} & \textcolor{black!45}{100} & \textcolor{black!45}{100} & \textcolor{black!45}{100} & \textcolor{black!45}{100} & 100.0 \\
\texttt{swap\_T} & \textcolor{black!45}{100} & \textcolor{black!45}{100} & \textcolor{black!45}{100} & \textcolor{black!45}{100} & \textcolor{black!45}{100} & 100.0 & \textcolor{black!45}{100} & \textcolor{black!45}{100} & \textcolor{black!45}{100} & \textcolor{black!45}{100} & \textcolor{black!45}{100} & 100.0 \\
\texttt{cover\_blocks} & \textcolor{black!45}{100} & \textcolor{black!45}{100} & \textcolor{black!45}{100} & \textcolor{black!45}{100} & \textcolor{black!45}{100} & 100.0 & \textcolor{black!45}{100} & \textcolor{black!45}{100} & \textcolor{black!45}{100} & \textcolor{black!45}{100} & \textcolor{black!45}{100} & 100.0 \\
\bottomrule
\end{tabular}

\end{table}

\begin{table}[H]
\caption{\textbf{Outcomes by stratum}: binary success rates over all \PairedEpisodes{} episodes per planner, and head-to-head counts over the \SharedEpisodes{} shared layouts.}
\label{tab:wtl}
\centering
\small
\begin{tabular}{@{}lrrrrrrr@{}}
\toprule
 & & & \multicolumn{2}{c}{Success rate} & \multicolumn{3}{c}{Shared layouts} \\
\cmidrule(lr){4-5}\cmidrule(l){6-8}
Stratum & Tasks & Episodes & \astra{} & \neon{} & \astra{} higher & tie & \neon{} higher \\
\midrule
Generalization, standard & 12 & 60 & 100.0\% & 81.7\% & 11 & 49 & 0 \\
Generalization, random & 12 & 60 & 98.3\% & 78.3\% & 11 & 48 & 0 \\
Precision & 8 & 40 & 95.0\% & 97.5\% & 1 & 37 & 2 \\
Long-horizon & 8 & 40 & 100.0\% & 82.5\% & 7 & 33 & 0 \\
Memory & 6 & 30 & 100.0\% & 100.0\% & 0 & 30 & 0 \\
\midrule
All & 46 & 230 & 98.7\% & 86.1\% & 30 & 197 & 2 \\
\bottomrule
\end{tabular}

\end{table}

\section{Sensitivity Analyses}
\label{app:sensitivity}

\Cref{tab:sensitivity} recomputes the scores on each sampled layout round separately. Taken one valid layout per task at a time, the overall score of \astra{} stays between \RoundAstraMin{} and \RoundAstraMax{} and its precision score between \RoundPrecAstraMin{} and \RoundPrecAstraMax{}, while \neon{} spans \RoundNeonMin{} to \RoundNeonMax{} overall. The mean difference over the \SharedEpisodes{} identical episodes, without stratification, is \MeanEpisodeDiff{} points.

\begin{table}[H]
\caption{\textbf{Sensitivity on the sampled layouts.} Precision and overall score of each planner over 46 episodes per subset, the overall gap, and head-to-head counts on shared layouts (45 in the fifth subset; 46 in all others).}
\label{tab:sensitivity}
\centering
\small
\begin{tabular}{@{}lrrrrrrc@{}}
\toprule
 & & \multicolumn{2}{c}{\astra{}} & \multicolumn{2}{c}{\neon{}} & & \\
\cmidrule(lr){3-4}\cmidrule(lr){5-6}
Subset of sampled layouts & Episodes & Prec & Overall & Prec & Overall & Gap & W / T / L \\
\midrule
All sampled layouts & 230 & 95.00 & 98.58 & 97.50 & 92.36 & +6.22 & 30 / 197 / 2 \\
First valid layout of each task & 46 & 87.50 & 96.88 & 100.00 & 94.38 & +2.50 & 7 / 38 / 1 \\
Second valid layout of each task & 46 & 100.00 & 100.00 & 100.00 & 90.16 & +9.84 & 7 / 39 / 0 \\
Third valid layout of each task & 46 & 100.00 & 99.17 & 100.00 & 92.60 & +6.56 & 5 / 41 / 0 \\
Fourth valid layout of each task & 46 & 87.50 & 96.88 & 100.00 & 94.90 & +1.98 & 5 / 40 / 1 \\
Fifth valid layout of each task & 46 & 100.00 & 100.00 & 87.50 & 89.79 & +10.21 & 6 / 39 / 0 \\
\bottomrule
\end{tabular}

\end{table}

\section{Failure Analysis}
\label{app:failures}

\textbf{\astra{} shortfalls.} Across all \PairedEpisodes{} episodes, \astra{} achieves a full score on \AstraFullTasks{} of \PairedTasks{} tasks and falls short on only \AstraFailCount{} episodes across \AstraFailTasks{} tasks: \AstraNotFullTasks{}. Each of those \AstraFailCount{} episodes ran to completion without runtime errors after the planner declared the task finished before the step limit.

\textbf{Precision.} Both planners reach 100 on all \PairedLayoutsWord{} layouts of seven of the eight precision tasks; only \task{play\us Xylophone} falls short (\AstraPrecNotFullScores{} for \astra{}; \NeonPrecNotFullScores{} for \neon{}).

\textbf{\neon{} shortfalls.} \neon{} achieves a full score on \NeonFullTasks{} of \PairedTasks{} tasks and averages below 50 on \NeonLowTaskCount{} multi-object or long-horizon tasks: \NeonLowTasks{}.

\textbf{Head-to-head differences.} Across the \SharedEpisodes{} identical layouts, \neon{} scores higher on \PairedLosses{} episodes: \EpisodeLossList{}. \astra{} scores higher on \PairedWins{} episodes across \EpisodeWinTasks{} tasks, winning at least \EpisodeWinOftenMin{} of \PairedLayouts{} layouts on \EpisodeWinOftenCount{} tasks: \EpisodeWinOftenList{}. Both planners had access to the same geometric measurements, so these differences lie in how the measurements were requested and used.

\section{Implementation Details}
\label{app:implementation}

\Cref{tab:interface} lists the part of the controller interface through which the planner reaches the map. \Cref{tab:constants} lists the constants of the map and of its use, as set in the evaluated code. They are the same for all tasks.

\begin{table}[H]
\caption{\textbf{How the planner reaches the map.} Calls marked 0 consume no control steps.}
\label{tab:interface}
\centering
\footnotesize
\begin{tabular}{@{}l@{\hspace{8pt}}l@{\hspace{8pt}}p{0.66\textwidth}@{}}
\toprule
Call & Steps & What the planner receives \\
\midrule
\texttt{locate} & 0 & objects matching a text prompt: position, extent, uncertainty, depth source, and a brief of the object's surfels (count, frames per point, viewing sectors, $\sigma$) or the statement that none exist \\
\texttt{get\_pointcloud} & 0 & trusted surfels of an object, mask or metric box with $\sigma_i$ and $n_i$; derived centre, heights, rim circle and its observed arc, axes, protrusion; the source (fused stereo, silhouette hull, none); the number of untrusted surfels withheld \\
\texttt{geometry\_view} & 0 & top, front and side projections of trusted surfels in a requested cube, optionally since a given step and with the planner's own 3D points marked \\
\texttt{inspect\_close}, \texttt{sweep\_views} & $>0$ & a wrist scan of a requested point from one or several directions, fused into the map \\
\texttt{update\_scene} & 0 & fusion of further stored wrist frames; optionally re-estimates coarse object positions from the map \\
\texttt{triangulate\_feature} & 0 & a 3D point fitted to pixel observations of one feature in several saved views, with inliers, ray residuals and the sensitivity to one pixel \\
\texttt{held\_object} & 0 & shape of the held object in the gripper frame and its extreme point along a requested direction, with its source \\
\texttt{check\_change} & 0 & comparison of saved head views near a 3D point, with recent surface measurements when available and an explicit occluded or ambiguous state otherwise \\
\texttt{plan} & 0 & chained static dry-run of \texttt{pick}, \texttt{place}, \texttt{move\_to}, \texttt{follow\_path} and \texttt{grasp}, propagating virtual joint, gripper and rigid-load states against observed geometry \\
\texttt{fit\_check}, \texttt{object\_progress} & 0 & clearance of a measured opening section, and comparison of matched 3D object points against rigid wrist motion \\
\texttt{bind\_payload} & 0 & re-binds a re-measured rigid load in the gripper frame after a detected grasp shift \\
\texttt{move\_to}, \texttt{pick}, \texttt{place}, \texttt{grasp} & $>0$ & motion and guarded-closure results, including rerouting over mapped geometry and contact/swept-finger checks \\
\bottomrule
\end{tabular}
\end{table}

\begin{table}[H]
\caption{\textbf{Constants of the evaluated system.}}
\label{tab:constants}
\centering
\footnotesize
\begin{tabular}{@{}lp{0.84\textwidth}@{}}
\toprule
Component & Setting \\
\midrule
Cameras & three RGB cameras, $640\times480$; intrinsics from the camera specification; wrist poses from forward kinematics \\
Keyframes & stored after $4$\,mm of translation or $1.5^\circ$ of rotation of a wrist camera \\
Stereo partners & same camera and scene epoch; baseline $15$--$240$\,mm; optical axes within $25^\circ$; baseline $\ge 20^\circ$ off the optical axis; baseline-to-distance ratio $0.08$--$1.25$; at most three partners \\
Requested scan & $6$\,cm sideways translation of the wrist at a $20$\,cm stand-off \\
Fusion schedule & view novelty $\ge 25$\,mm (rotation via a $0.25$\,m lever); two frames after each motion block; up to 24 per turn in the background \\
Depth validity & range $0.075$--$1.15$\,m; $\sigma \le 18$\,mm; depth discontinuities above $14$\,mm removed; robot silhouette dilated by 9 pixels; depth more than $20$\,mm below the table removed with a 7-pixel margin, and the depth image rejected if such pixels exceed $10\%$ \\
Map & $2$\,mm cells; matching noise $\delta = 0.25$ pixel; floor $\sigma_0 \ge 1$\,mm; at most $4.2\times10^5$ surfels, least certain table-level ones dropped first \\
Carving & margin $\max(12\,\text{mm}, 3.5\sigma)$; only by observations with $\sigma < 8$\,mm; late-frame veto over the last 64 depth views \\
At-rest test & other arm's joints within $3$\,mrad, jaws within $1$\,mm; a head-camera change above 12 grey levels over $\ge 60$ pixels marks a change \\
Height field & $20$\,mm cells; third-highest surfel seen in $\ge 2$ frames; widened by one cell; margin $15$\,mm; for free-space moves with horizontal travel $\ge 45$\,mm \\
Object points & surfels inside the mask cone, clustered on an $8$\,mm grid; clusters kept if nearest on at least a fifth as many rays as the largest \\
Fallbacks & silhouette hull on a $4$\,mm grid from two or more cameras; single-view position on the table plane with $\sigma = 35$\,mm \\
Planner loop & multiple read-only \texttt{python}/\texttt{skill} calls per turn in a persistent sandboxed notebook, followed by one final action program; at most 45 turns per episode; single task-agnostic prompt with on-demand API help \\
\bottomrule
\end{tabular}
\end{table}

\section{Public Reference Details}
\label{app:reference}

\Cref{tab:reffull} lists all \RefRows{} entries on the Agent board of the official RoboDojo leaderboard \citep{robodojo2026leaderboard} (cached \RefCacheDate{}; site stamp ``Updated \RefSiteStamp{}'').

\textbf{Average.} The board ranks by ``Avg.\ (w/o Open)'', defined as the equal-weight mean of generalization, precision, long-horizon and memory. For \RefIncludesOpen{} entries whose listed average includes the open category, we report the four-dimension mean following the board's convention ($^{\ddagger}$).

\textbf{Star.} Starred entries (\RefStarred{} of \RefRows{}) are marked by the site as having documented differences from the latest Agent Track rules and appear under ``RoboDojo-Agent$^{*}$ $\cdot$ Rule differences $\cdot$ unranked'' unless the mixed view is selected.

\textbf{Agent column.} The column follows the site's listed model assignment; entries without an explicit mapping display the default label \RefDefaultAgent{} ($^{\circ}$ in \cref{tab:reffull}; \RefDefaultAgentRows{} entries). As noted in their respective reports, PyRUA-REAL executes programs frozen before testing \citep{wang2026pyruareal} and BennuFork calls no language model at test time \citep{sun2026bennufork}; GPT-6 Astra is the benchmark team's reference agent \citep{zhang2026unexpected}.

Official-board entries are evaluated under the benchmark's protocol and are included alongside our local runs for reference.

\begin{table}[H]
\caption{\textbf{The Agent board of the official RoboDojo leaderboard} (cached \RefCacheDate{}; context only). $^{*}$: evaluated with documented rule differences, unranked on the site. $^{\circ}$: the site's default entry in its Agent column. $^{\ddagger}$: mean of the four listed dimensions, because the stored average includes the open category.}
\label{tab:reffull}
\centering
\scriptsize
\setlength{\tabcolsep}{3.4pt}
\begin{tabular}{@{}llllrrrrrrr@{}}
\toprule
Solution & Contributor & Type & Agent column & Gen-S & Gen-R & Gen & Prec & Long & Mem & Avg. \\
\midrule
HexaShell$^{*}$ & HexaFuture & Agent & GPT-6.2 Astra & 84.22 & 83.23 & 83.72 & 86.44 & 89.71 & 99.33 & 89.80 \\
HyperBrain-RSI$^{*}$ & Hyperplane Robotics & Agent & GPT-6.2 Astra & 85.98 & 83.68 & 84.83 & 85.24 & 90.56 & 98.17 & 89.70 \\
HERON-WorldRUA & SCALABOT & Agent & GPT-6.2 Astra & 76.67 & 77.43 & 77.05 & 81.23 & 87.20 & 98.00 & 85.87 \\
Mibot-RUA$^{*}$ & Xiaomi Robotics & Agent & GPT-6 Astra$^{\circ}$ & 74.87 & 75.27 & 75.07 & 76.39 & 87.09 & 97.23 & 83.94 \\
PyRUA-REAL$^{*}$ & PKU DAGroup \& Engine AI & Agent & GPT-6 Astra$^{\circ}$ & 64.75 & 56.55 & 60.65 & 93.04 & 84.62 & 87.35 & 81.42 \\
BennuFork$^{*}$ & RoboScience & Agent & MiMo-V2.6-Pro & 77.95 & 63.58 & 70.77 & 90.62 & 73.41 & 85.55 & 80.09 \\
SOLVE$^{*}$ & NVIDIA & Agent & GPT-6 Astra$^{\circ}$ & 66.55 & 67.29 & 66.92 & 83.59 & 72.65 & 94.83 & 79.50 \\
ME\_Brain\_RSI$^{*}$ & Li Auto Inc. & Agent & GPT-6 Astra$^{\circ}$ & 65.58 & 59.92 & 62.75 & 83.69 & 75.49 & 85.62 & 76.89 \\
RPent-HarnessVLA$^{*}$ & RPent Team & Agent + WAM & GPT-6.2 Astra & 81.37 & 65.10 & 73.23 & 77.89 & 76.69 & 79.60 & 76.85 \\
SOLVE-Base & NVIDIA & Agent & GPT-6.2 Astra & 69.40 & 68.32 & 68.86 & 64.67 & 72.58 & 93.00 & 74.78 \\
Q0-Preview$^{*}$ & Qoo Tech & Agent & Claude Opus 5.5 & 64.75 & 63.25 & 64.00 & 65.30 & 69.80 & 93.68 & 73.20$^{\ddagger}$ \\
Agent-as-Policy$^{*}$ & Realworld Labs & Agent & GPT-6 Astra$^{\circ}$ & 61.60 & 59.65 & 60.63 & 51.92 & 52.56 & 88.75 & 63.46$^{\ddagger}$ \\
GO-3 Nano Preview$^{*}$ & AGIBOT & Agent + WAM & Qwen 3.5-2B & 45.93 & 26.97 & 36.45 & 78.65 & 68.21 & 64.50 & 61.95$^{\ddagger}$ \\
SenseNova-RoboRSI$^{*}$ & SenseNova & Agent + VLA & GPT-6 Astra$^{\circ}$ & 56.58 & 53.15 & 54.87 & 40.16 & 66.41 & 66.97 & 57.10$^{\ddagger}$ \\
PyRUA-Lean$^{*}$ & PKU DAGroup & Agent & GPT-6 Astra$^{\circ}$ & 50.47 & 46.07 & 48.27 & 44.77 & 54.30 & 68.40 & 53.94$^{\ddagger}$ \\
HexaShell-Preview$^{*}$ & HexaFuture & Agent & GPT-6 Astra$^{\circ}$ & 43.28 & 35.15 & 39.22 & 41.25 & 42.91 & 84.53 & 51.98$^{\ddagger}$ \\
JoyAI-VL$^{*}$ & Joy Future Academy & Agent & JoyAI-VL & 32.40 & 29.85 & 31.13 & 44.32 & 40.46 & 78.77 & 48.67$^{\ddagger}$ \\
WorldScape-R\textsuperscript{2}SI$^{*}$ & Manifold AI & Agent + WAM & GPT-6 Astra$^{\circ}$ & 46.62 & 39.28 & 42.95 & 23.51 & 51.48 & 65.78 & 45.93$^{\ddagger}$ \\
ActBridge v1.0 & Yaowu Tech & Agent & GPT-6.2 Sol & 34.27 & 28.82 & 31.54 & 28.22 & 41.20 & 72.95 & 43.48 \\
EmbodiedEvo$^{*}$ & Einsia.AI & Agent & GPT-6 Astra$^{\circ}$ & 34.55 & 35.88 & 35.22 & 25.15 & 33.83 & 79.40 & 43.40$^{\ddagger}$ \\
PhysicalRSI$^{*}$ & HKU MMLab \& KAI & Agent + VLA & GPT-6 Astra$^{\circ}$ & 31.57 & 11.04 & 21.31 & 38.05 & 46.37 & 46.74 & 38.12$^{\ddagger}$ \\
GPT-6 Astra & RoboDojo Team & Agent & GPT-6 Astra$^{\circ}$ & 35.32 & 31.40 & 33.36 & 12.65 & 21.45 & 43.04 & 27.63$^{\ddagger}$ \\
DeepSeek V4.1 Flash & RoboDojo Team & Agent & DeepSeek V4.1 Flash & 2.42 & 2.42 & 2.42 & 1.75 & 2.12 & 2.17 & 2.12$^{\ddagger}$ \\
GPT-5.5 & RoboDojo Team & Agent & GPT-5.5 & 0.17 & 0.22 & 0.20 & 0.42 & 0.51 & 1.67 & 0.70$^{\ddagger}$ \\
\bottomrule
\end{tabular}

\end{table}

\end{document}